\documentclass{article}

\usepackage{microtype}
\usepackage{graphicx}
\usepackage{subcaption}
\usepackage{booktabs}
\usepackage{colortbl}
\definecolor{rowgray}{gray}{0.92}
\usepackage{xspace}
\newcommand{\ours}{DexSkydive\xspace}

\usepackage{hyperref}

\usepackage[preprint]{icml2027}

\usepackage{amsmath}
\usepackage{amssymb}
\usepackage{mathtools}
\usepackage{amsthm}

\usepackage[capitalize,noabbrev]{cleveref}
\crefname{figure}{Fig.}{Figs.}
\Crefname{figure}{Fig.}{Figs.}
\crefname{equation}{Eq.}{Eqs.}
\Crefname{equation}{Eq.}{Eqs.}

\theoremstyle{plain}

\theoremstyle{definition}

\theoremstyle{remark}

\usepackage[textsize=tiny]{todonotes}

\icmltitlerunning{\ours{}: Computer-Use Agents Steer In-Hand Manipulation}

\begin{document}

\twocolumn[
  \icmltitle{\ours{}: Real-Time Computer-Use Agents Steer In-Hand Manipulation through a Curve Dynamics Model}
  
  \icmlsetsymbol{equal}{*}

  \icmlsetsymbol{corr}{$\dagger$}
  \begin{icmlauthorlist}
    \icmlauthor{Haoyu Zhao}{yyy}
    \icmlauthor{Xudong Wang}{yyy}
    \icmlauthor{Feibo Duan}{yyy}
    \icmlauthor{Weiguang Zhao}{yyy}
    \icmlauthor{Chen Gao}{yyy} \\
    \icmlauthor{Jianshu Zhou}{yyy}
    \icmlauthor{Shuicheng Yan}{yyy,corr}
  \end{icmlauthorlist}
  \vskip 0.06in
  {\centering\normalsize $^{1}$National University of Singapore\par}
  \vskip 0.06in

  \icmlaffiliation{yyy}{National University of Singapore, Singapore}

  \icmlcorrespondingauthor{Shuicheng Yan}{yansc@nus.edu.sg}

  \icmlkeywords{Dexterous Manipulation, In-Hand Manipulation, Computer-Use Agents, Graphical User Interfaces, Motion Synthesis}

  \vskip 0.12in
  {\begin{center}
    \includegraphics[width=\textwidth]{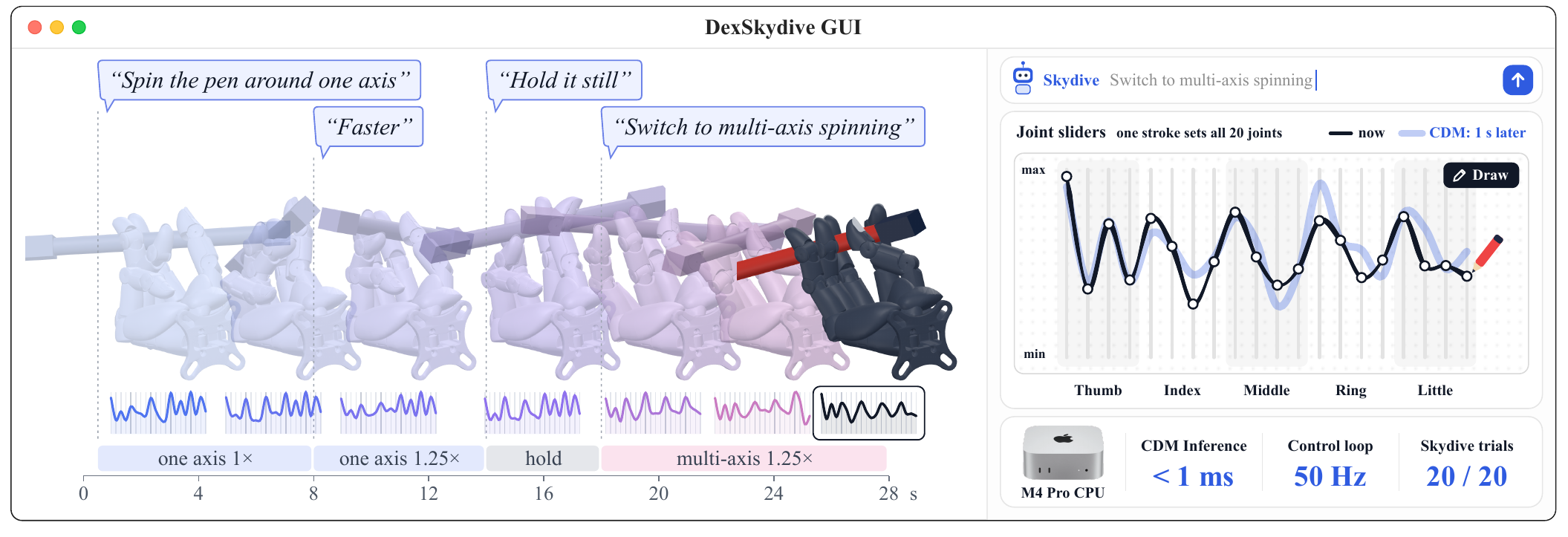}
    \vskip -0.05in
    \captionof{figure}{\textbf{\ours lets a real-time computer-use agent steer a dexterous hand through a GUI of joint-slider curves.} Left: four semantic commands of the kind Skydive issues steer the Wuji Hand~2 spinning a pen in MuJoCo, and the curve below each hand is its pose. Right: the last pose on the sliders, where one stroke sets all 20 joints. The Curve Dynamics Model (CDM) redraws this stroke every 20\,ms (black) and previews it 1\,s ahead (blue). On an M4~Pro CPU, the loop runs at 50\,Hz and Skydive spins the pen in all 20 trials.}
    \label{fig:teaser}
  \end{center}}
  \vskip 0.2in
]

\printAffiliationsAndNotice{\textsuperscript{$\dagger$}Corresponding author. }

\begin{abstract}
Real-time computer-use agents such as Skydive can operate any software through its GUI, but the GUIs of robots were not designed for them, least of all for dexterous manipulation. A dexterous hand appears as a list of separate joint sliders, so an agent has to spread a single hand pose over many drags and many time steps while the object in the hand keeps moving. We present \ours, a framework that pairs a GUI built for computer-use agents with a model that makes complex manipulation real-time. The GUI replaces the sliders with one curve over all joints, which an agent reads at a glance and writes with a single stroke. Our semantic Curve Dynamics Model (CDM) turns each command of the agent into the evolution of this curve at the rate of contact and rolls it seconds ahead, so that the GUI shows where the hand is heading, while a frozen residual policy adds the contact correction. On this GUI, Skydive forms gestures such as a fist or a victory sign on an Allegro Hand with one stroke each. On pen spinning with the Wuji Hand 2 in MuJoCo, DexSkydive spins the pen through the CDM in all 20 trials, and the hand keeps the pen in 36 of 40 sessions in which the command changes every few seconds, with the whole loop running at 50 Hz. To our knowledge, DexSkydive is the first system to control a dexterous hand through one curve over all joints, which lets computer-use agents steer it in real time. \mbox{Project page: \href{https://gulucaptain.github.io/DexSkydive/}{gulucaptain.github.io/DexSkydive}}.
\end{abstract}

\section{Introduction}
\label{sec:intro}

Computer-use agents now act on a live screen. They operate applications through the same windows, buttons and text boxes that people use~\citep{wang2026opencua}, and Skydive~\citep{openai2026skydive} watches a desktop and responds to spoken instructions within a fraction of a second. Robots already come with such interfaces, since simulators and teleoperation tools expose every joint of an arm or a hand as a slider. An agent that operates these GUIs could control a robot without being trained on it. By contrast, language models that write robot code or call skills~\citep{liang2023code,ahn2022can} rely on an API built for each robot, and vision-language-action models~\citep{brohan2023rt,black2024pi_0} learn from demonstrations collected on the robot they drive. A dexterous hand is the hardest test of the GUI route: its twenty joints must move together while the contacts with a held object change from one moment to the next, so every motion has to react to the object instead of following a plan that is fixed before the hand even moves.

These GUIs were designed for people, not for computer-use agents, and two mismatches stand between such an agent and a dexterous hand. The first is one of representation: a GUI that lists each joint as its own slider makes the agent read twenty numbers to recognize one pose and spread one change of pose over twenty drags and as many time steps. The second is one of time. A real-time agent is fast for a desktop but not for contact: when Skydive draws on the GUI of a hand, one stroke takes 0.87\,s from the frame it sees to the release of the pointer, whereas spinning a pen needs a correction of all joints every 20\,ms from the current state of the pen. A stroke thus lands 43 control steps after its frame. The bottleneck is therefore the interface to the hand, not the skill of the computer-use agent that is operating the GUI.

We propose \ours, a framework that pairs a GUI built for computer-use agents with a model that makes complex manipulation real-time (\cref{fig:teaser}). The GUI replaces the separate sliders with one curve over all joints. A hand pose is one such curve, in which a bending finger is a local bump and a firmer grasp is a shift of a whole finger group, so an agent takes in the pose at a glance and writes it with one stroke instead of one drag per joint. A motion is the evolution of this curve over time, and the evolution is smooth: between two control steps, the reference moves only 0.38 of the twenty joints by more than 2\textdegree\ on average. A model can learn this evolution and write the curve at the rate of contact, while the agent writes only intent at its own rate.

This model is our semantic Curve Dynamics Model (CDM). A text encoder maps a command such as ``Switch to multi-axis spinning'' to semantic parameters: a motion class, a speed, offsets of the grip, thumb and index joints, and flags that hold the pen still or perform a motion once. The CDM turns these parameters into the evolution of the curve. Its core is a motion field, a network of 0.23\,M parameters that stores 25 demonstrated pen-spinning motions as a continuous function of clip and phase, and a graph of safe switching points moves it from one motion to the next. The CDM thus draws the reference curve every 20\,ms without reading any clip data at run time. Because it draws the curve step by step, it can also run ahead of the hand. It rolls the curve 3\,s forward in about 0.2\,ms, and the GUI shows the curve one second ahead, so the agent sees where the hand is heading before its next command. A residual policy released with the hand\footnote{\url{https://github.com/wuji-technology/wuji-mjlab}\label{fn:wuji}} adds the correction from the pen state at every step. Both models train on the CPU of one Mac mini without any computer-use agent in the loop, so an agent joins only at run time, just as a person would sit down at the same GUI and type the very same commands into its text box.

We test both parts with Skydive. On the GUI, it draws a fist, a victory sign and an approximate OK sign on a 16-joint Allegro Hand with one stroke each. A stroke of 0.87\,s cannot follow a pen that needs a correction every 20\,ms, and drawing by hand Skydive completes pen spinning with the Wuji Hand~2 in MuJoCo~\citep{todorov2012mujoco} in none of 20 trials. Through the CDM, it spins the pen in all 20 trials and steers it with new commands while the pen turns. Under random commands, the hand keeps the pen in 36 of 40 sessions of 40\,s with the motion field drawing the curve, and the CDM previews the next three seconds within 0.144\,rad RMSE over the 20 joints on held-out commands. The text encoder recovers every parameter for 90.1\% of held-out phrasings and the motion class for 96.4\% of phrasings with new wording, and the whole loop runs at 50\,Hz on the same device. Our three main contributions are listed as follows: {\setlength{\topsep}{3pt}\setlength{\partopsep}{0pt}
\begin{itemize}
  \setlength{\itemsep}{1pt}\setlength{\parskip}{0pt}
  \item We present \ours, to our knowledge the first system in which semantic commands steer in-hand manipulation of a dexterous hand through a GUI in real time, and show in simulation that Skydive spins a pen through it in all 20 trials under live commands.
  \item We design a GUI for computer-use agents on dexterous hands. One curve over all joints, which an agent follows at a glance and sets with one stroke, replaces the separate sliders, as Skydive shows for several gestures.
  \item We introduce the semantic Curve Dynamics Model, which compresses demonstrated dexterous motions into a motion field, draws the curve every 20\,ms without any clip library at run time and rolls it seconds ahead, so the GUI shows where the hand is heading.
\end{itemize}}

\begin{figure*}[t]
  \centering
  \includegraphics[width=0.9\textwidth]{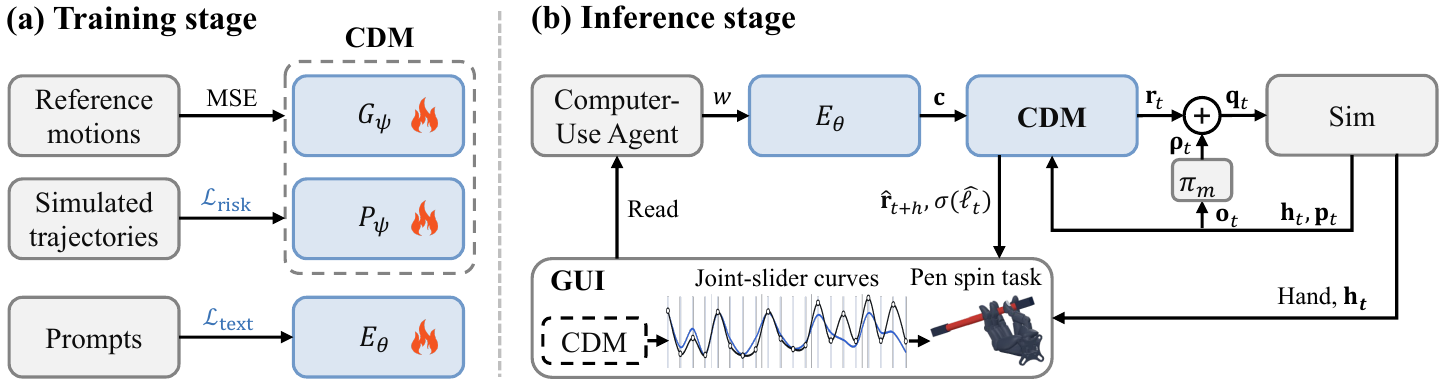}
  \caption{\textbf{\ours is trained offline without a computer-use agent and runs as a real-time loop with one.} (a) Training stage: each module fits its own data, the CDM motion field $G_\psi$ on reference motions (25 clips retargeted from human video), its risk head $P_\psi$ on simulated trajectories (500 sessions of random commands in MuJoCo), and the text encoder $E_\theta$ on prompts (LLM phrasings of 23 intents). (b) Inference stage: the computer-use agent reads the GUI and types a sentence $w$, $E_\theta$ turns it into parameters $\mathbf{c}$, and the CDM draws the reference curve $\mathbf{r}_t$ every 20\,ms. The frozen residual policy $\pi_m$ adds the correction $\boldsymbol{\rho}_t$ from its observation $\mathbf{o}_t$ of the hand and pen state, and the simulator (Sim) returns the rendered hand and measured joint angles $\mathbf{h}_t$ to the GUI. The CDM writes its preview $\hat{\mathbf{r}}_{t+h}$ and drop risk $\sigma(\hat{\ell}_t)$ to the GUI at 10\,Hz. In the GUI, the CDM (dashed) draws the joint-slider curves that move the hand in the pen-spinning task. The curves, current in black and the CDM preview 1\,s ahead in blue, come from a real session. Flames mark trained modules.}
  \label{fig:pipeline}
\end{figure*}

\section{Related Work}
\label{sec:related}

\paragraph{Language and agents for robot control.}
Language models plan with skills or write robot code~\citep{ahn2022can,liang2023code}, but each robot needs an API designed for it. Vision-language-action models~\citep{brohan2023rt,black2024pi_0} map images and instructions to actions, and Interactive Language~\citep{lynch2023interactive} lets a person redirect a tabletop robot in real time, but both learn from large language-labeled datasets on the robot they control. Computer-use agents~\citep{wang2026opencua,openai2026skydive} operate GUIs without robot-specific data, but a robot GUI shows each joint as its own slider, which an agent can neither take in at a glance nor move at the 50\,Hz rate of contact.

\paragraph{Dexterous in-hand manipulation.}
Reinforcement learning in simulation has produced multi-fingered hands that reorient objects~\citep{andrychowicz2020learning} and spin pen-like objects~\citep{wang2024penspin}. Each policy is fixed by its training reward, so changing the speed or posture of the motion means a new reward and new training. Residual policies~\citep{johannink2019residual} instead add a learned correction to a reference motion, and those we use\footref{fn:wuji} follow clips retargeted from human video. \ours keeps them frozen and lets commands rewrite the reference curve as the hand moves, so speed and posture change without retraining.

\paragraph{Motion synthesis from clips.}
Character animation recombines clips in real time: motion graphs~\citep{kovar2002motion} switch clips at frames where they match, and phase-functioned networks~\citep{holden2017phase} produce the next pose from a phase and user input in milliseconds. Both animate kinematic characters, where any smooth transition is valid. A hand holding a pen can switch only where the contacts allow it, so the CDM pairs a phase-indexed motion field with a graph of pen-safe switching points, and rolls the curve ahead so the agent sees a change before it happens.

\section{Method}
\label{sec:method}

\ours lets a computer-use agent control a dexterous hand through a GUI that the agent and the Curve Dynamics Model (CDM) both read and write (\cref{fig:pipeline}). The hand has $J=20$ actuated joints, and the GUI shows one slider per joint, side by side, so the target pose at control step $t$ is a single curve $\mathbf{q}_t\in\mathbb{R}^{J}$ across the sliders. Control runs on two clocks. The agent acts at the level of intent: it reads the screen every few seconds and issues a semantic command such as ``Switch to multi-axis spinning''. The curve has to change at the level of contact, every $\Delta=20$\,ms from the state of the hand and the pen. Two models that we train connect the clocks. A text encoder turns a command into semantic parameters, and the CDM turns the parameters into the evolution of the curve: it draws the reference curve at every control step and rolls it forward, so that the agent sees where the hand is heading before its next command. A frozen residual policy from prior work adds the fast correction from the pen state. Neither model needs the agent during training, so the agent enters only at run time, exactly like a person who sits at the same GUI.

\begin{figure*}[t]
  \centering
  \includegraphics[width=\textwidth]{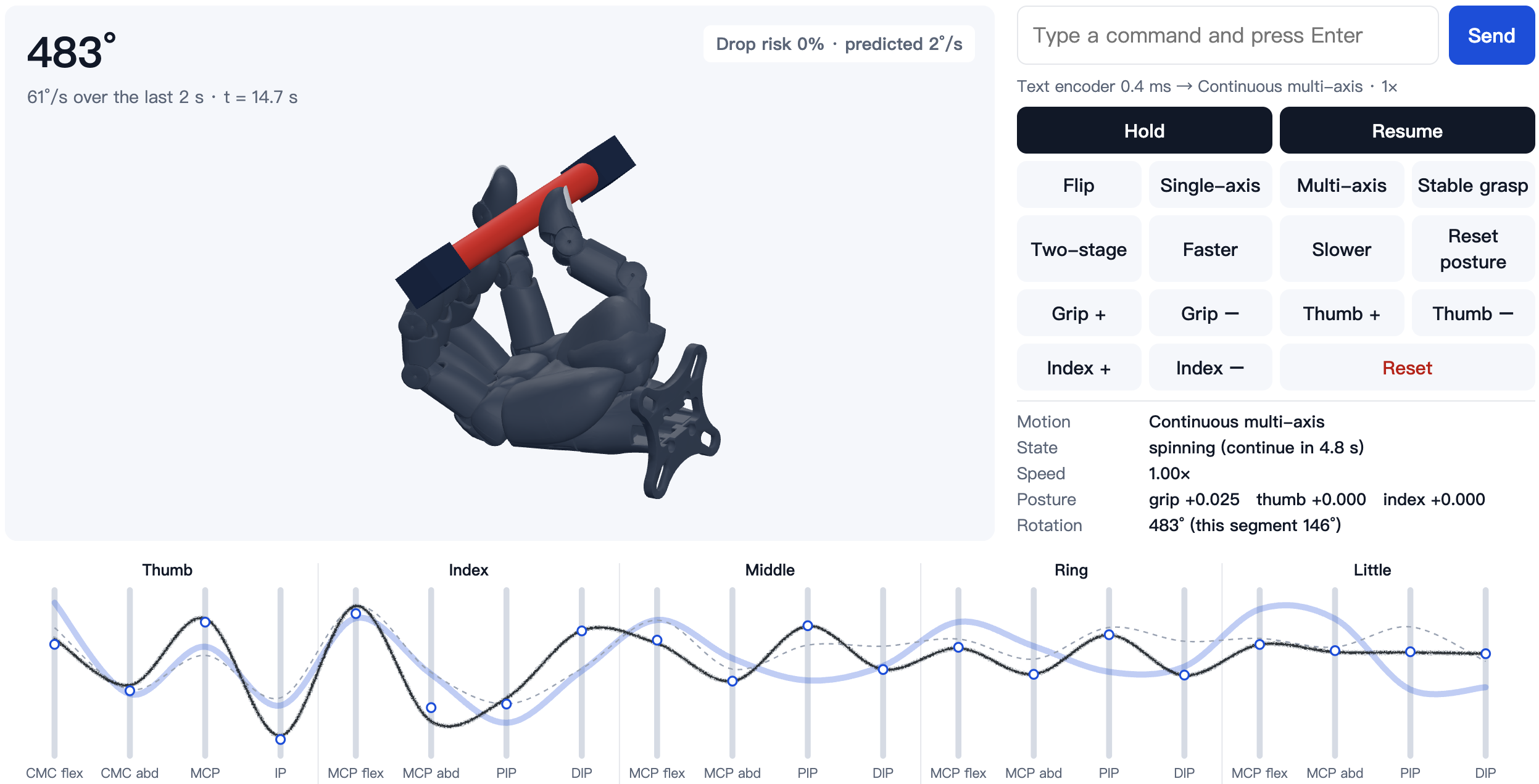}
  \caption{\textbf{The GUI shows the agent the hand, the joint-slider curves and where the curve is heading.} Screenshot taken a few seconds after the text command ``Switch to multi-axis spinning'', once the hand has switched to the new motion. Left: the rendered hand and pen, with the drop risk and spin rate that the CDM predicts. Right: the text box and buttons through which the agent writes, and the current semantic parameters $\mathbf{c}$. Bottom: twenty joint sliders grouped by finger, carrying the curve $\mathbf{q}_t$ sent to the motors (black stroke), the reference $\mathbf{r}_t$ (dashed), the measured joint angles $\mathbf{h}_t$ (dots) and the CDM preview $\hat{\mathbf{r}}_{t+1\,\mathrm{s}}$ (light blue), which the CDM updates at 10\,Hz.}
  \label{fig:gui}
\end{figure*}

\subsection{Joint-Slider Curves as a GUI}
\label{sec:gui}

A robot GUI that lists each joint as a separate slider asks an agent to read twenty numbers to recognize one pose and to move twenty controls to change it. Placing the sliders side by side removes both costs. Let $[l_j,u_j]$ be the range of joint $j$. The GUI draws slider $j$ at horizontal position $j$ and marks it at the normalized height of the joint angle
\begin{equation}
  \bar{q}_{t,j} = \frac{q_{t,j}-l_j}{u_j-l_j}\in[0,1],
  \label{eq:curve}
\end{equation}
and the polyline through the $J$ marks is the \emph{joint-slider curve} of step $t$. The sliders are grouped by finger, so a bending finger appears as a local bump and a firmer grasp as a shift of a whole group. A pose thus becomes one shape that an agent takes in at a glance, and a motion becomes the evolution $(\mathbf{q}_t)_t$ of that shape over time, which the agent can follow on the screen like a moving line on a live chart.

Besides the rendered hand and pen, the GUI (\cref{fig:gui}) draws four curves on the sliders: the curve $\mathbf{q}_t$ sent to the motors, the reference $\mathbf{r}_t$ that it corrects, the measured joint angles $\mathbf{h}_t$, and the reference that the CDM previews one second ahead, next to the drop risk and spin rate that it predicts. The agent writes through a text box or buttons for common intents. A command does not set slider values. It sets the semantic parameters that drive the CDM,
\begin{equation}
  \mathbf{c}=\big(m,\,s,\,\mathbf{k},\,b^{\mathrm{hold}},\,b^{\mathrm{once}}\big),
  \label{eq:params}
\end{equation}
where $m\in\mathcal{M}$ is one of five motion classes (single-axis flip, continuous single-axis spinning, continuous multi-axis spinning, stable-grasp rotation and two-stage multi-axis rotation), $s\in\{0.75,1,1.25,1.5\}$ is a speed factor, $\mathbf{k}\in\{0,\pm0.025,\pm0.05\}^3$ offsets the grip, thumb and index joints in radians, $b^{\mathrm{hold}}$ asks the hand to hold the pen still, and $b^{\mathrm{once}}$ asks for one execution of the motion. A number of turns or seconds in a command sets when the command ends. The agent could in principle draw $\mathbf{q}_t$ itself, but a reference curve replayed without feedback drops the pen within seconds (\cref{sec:exp-ablation}), because pen spinning needs a correction from the pen state at every step. The agent therefore steers the curve through $\mathbf{c}$, the CDM turns $\mathbf{c}$ into a reference curve, and a residual policy supplies the fast correction that only the state of the pen can determine.

\paragraph{Execution.}
The reference curve $\mathbf{r}_t$ that the CDM draws does not spin the pen on its own. For the current class $m$, a residual policy $\pi_m$ released with the hand\footref{fn:wuji} reads an observation $\mathbf{o}_t$ of the reference target, joint angles and velocities, the pen axis and its last action, and its clipped, smoothed output is added to the reference as a correction $\boldsymbol{\rho}_t$,
\begin{equation}
  \begin{aligned}
  \boldsymbol{\rho}_t&=\alpha\,\mathrm{clip}\big(\beta\,\pi_m(\mathbf{o}_t),
  -\bar{\rho},\bar{\rho}\big)+(1-\alpha)\,\boldsymbol{\rho}_{t-1},\\
  \mathbf{q}_t&=\mathbf{r}_t+\boldsymbol{\rho}_t,
  \end{aligned}
  \label{eq:residual}
\end{equation}
with the released constants $\alpha=\beta=0.5$ and $\bar{\rho}=0.6$\,rad. We use the five released policies without change. The curve that the GUI draws is thus the sum of a slow reference that semantics set through the CDM and a fast correction that the pen sets anew at each 20\,ms control step of the loop.

\subsection{Text Encoder}
\label{sec:text}

Commands arrive as free text and often refer to the current state, as in ``faster'', ``a bit tighter'' or ``ease the grip''. The text encoder $E_\theta$ therefore reads the sentence $w$ together with the previous parameters $\mathbf{c}^{-}$ and predicts the speed and the offsets as changes rather than absolute values, so that ``faster'' means the same step in every state. It also has to run in about a millisecond on a CPU, so that a command reaches the curve at the next control step. We hash every lowercased word of $w$ and the character trigrams inside it into $B=4096$ buckets, which tolerates small spelling variants, and average their embeddings $\mathbf{E}_b\in\mathbb{R}^{96}$:
\begin{equation}
  \begin{aligned}
  \mathbf{e}(w)&=\frac{1}{|\mathcal{T}(w)|}\sum_{b\in\mathcal{T}(w)}\mathbf{E}_b,\\
  \mathbf{y}&=f_\theta\big([\mathbf{e}(w);\,\mathbf{v}(\mathbf{c}^{-})]\big)\in\mathbb{R}^{11},
  \end{aligned}
  \label{eq:text}
\end{equation}
where $\mathcal{T}(w)$ is the multiset of hashed tokens, $f_\theta$ is an MLP with two hidden layers and $\mathbf{v}(\cdot)$ stacks a one-hot class, the two flags, the speed in steps of 0.25 and the offsets in steps of 0.025\,rad. The output $\mathbf{y}$ holds five class logits, two flag logits, a speed change $y_s$ and three offset changes $\mathbf{y}_k$, and is decoded into new parameters $\mathbf{c}$ relative to $\mathbf{c}^{-}$ as
\begin{equation}
  \begin{aligned}
  m&=\operatorname*{arg\,max}_{i\le 5}\, y_i,\qquad
  s=\Pi_s\big(s^{-}+0.25\,\lfloor y_s\rceil\big),\\
  \mathbf{k}&=\Pi_k\big(\mathbf{k}^{-}+0.025\,\lfloor\mathbf{y}_k\rceil\big),
  \end{aligned}
  \label{eq:decode}
\end{equation}
with the flags set where their sigmoid exceeds one half, $\lfloor\cdot\rceil$ rounding to the nearest integer and $\Pi$ clipping to the range.

Training needs no labeled commands. Each of 23 intents is a map $a:\mathcal{C}\to\mathcal{C}$ on the parameter space, such as setting $b^{\mathrm{hold}}=1$ or raising $s$ by one step. A training pair joins phrasings of one to three intents $a_1,\dots,a_n$, written offline by an LLM, into one sentence $w$ and draws random previous parameters $\mathbf{c}^{-}$, so its target is $\mathbf{c}=a_n\circ\cdots\circ a_1(\mathbf{c}^{-})$. The loss sums a cross entropy on the class, binary cross entropies on the flags and squared errors on the changes:
\begin{equation}
  \begin{split}
  \mathcal{L}_{\mathrm{text}}={}&\mathrm{CE}(m)+\mathrm{BCE}(b^{\mathrm{hold}})
  +\mathrm{BCE}(b^{\mathrm{once}})\\
  &+\tfrac12\big\|(y_s,\mathbf{y}_k)-\boldsymbol{\Delta}^{\star}\big\|^2,
  \end{split}
  \label{eq:textloss}
\end{equation}
where $\boldsymbol{\Delta}^{\star}$ is the target change in the same steps. Simple rules read the number of turns or seconds from the sentence.

\subsection{Curve Dynamics Model}
\label{sec:cdm}

A command does not name a curve. It changes how the curve evolves, and it can take effect only at some moments, because the pen is safe only in some configurations. The CDM therefore treats the joint-slider curve as the output of a dynamical system whose state the commands change. Its state $\mathbf{x}_t=(i_t,\phi_t,s_t,\mathbf{k}_t,b^{\mathrm{hold}}_t,e_t)$ holds the current clip $i_t$ of class $m_t$, its phase $\phi_t$, the speed, the posture offsets, the hold flag and a pending change $e_t$, and a neural motion field renders this state as the joint-slider curve shown on the GUI.

\paragraph{Motion field.}
The motions of the five classes come from 25 reference clips retargeted from human video\footref{fn:wuji}, the clips that the residual policies hold at normal speed. The CDM stores them in a neural field $G_\psi(i,\phi)$ that returns the reference curve $\mathbf{r}\in\mathbb{R}^{J}$ together with what else the policy observes of the reference: two points on the reference pen axis, the positions of 21 hand links and the reference spin angle, 90 values in all. Each clip owns a learnable one-dimensional feature grid at $L=6$ resolutions, with nodes every $2^{7-l}$ control steps at level $l$. The features at phase $\phi$ are interpolated linearly at every level and decoded by an MLP $f_\psi$,
\begin{equation}
  G_\psi(i,\phi)=f_\psi\big(\big[\mathbf{g}^{(1)}_{i}(\phi);\dots;\mathbf{g}^{(L)}_{i}(\phi)\big]\big),
  \label{eq:field}
\end{equation}
trained with a squared error on standardized outputs over all 16,102 frames of the 25 clips. Coarse levels carry the slow course of a clip and fine levels its fast details, so a field of 230,898 parameters replaces the 23\,MB of clip data, and at run time the system loads no clip, only the field weights.

\paragraph{Curve dynamics.}
Under the parameters $\mathbf{c}$, the clip advances at speed $s_t$ and the posture offsets shift the joints,
\begin{equation}
  \phi_{t+1}=\phi_t+s_t\,\Delta,\qquad
  \mathbf{r}_t=G_\psi(i_t,\phi_t)_{1:J}+\mathbf{B}\,\mathbf{k}_t,
  \label{eq:reference}
\end{equation}
where $\mathbf{B}\in\{0,1\}^{J\times3}$ assigns each posture offset to its joints and $\mathbf{k}_t$ follows $\mathbf{k}$ at a bounded rate. A hold, a class switch or the continuation of a clip near its end cannot take effect at an arbitrary phase. A switching graph, built once in simulation, records at clip phases spaced 0.5\,s apart whether holding there keeps the pen and whether, and at which phase, a switch to each class is safe. The CDM keeps such a change as the pending change $e_t$, applies it at the next safe node and blends from the old to the new curve over 0.4\,s, so that the drawn curve never jumps, even when the class changes.

\paragraph{Preview.}
Because these dynamics are explicit, the CDM can show where the curve is heading. It copies its state and advances it by \cref{eq:reference} for three seconds without simulating the hand or the pen, which gives the preview
\begin{equation}
  \hat{\mathbf{r}}_{t+h}=\mathbf{r}\big(\mathbf{x}_{t+h}\,\big|\,\mathbf{x}_t,\mathbf{c}\big),\qquad
  h\in\mathcal{H}=\{0.5,1,\dots,3\}\,\mathrm{s},
  \label{eq:preview}
\end{equation}
the reference that the latest command will produce unless the pen forces a change of plan. The rollout takes 0.2\,ms, and the GUI draws $\hat{\mathbf{r}}_{t+1\,\mathrm{s}}$ on the sliders as a faint curve.

\paragraph{Risk and spin rate.}
Whether the pen drops depends on contact, which the preview leaves out. A small MLP head $P_\psi$ of the CDM therefore reads the state of the hand and the pen together with the two latest commands,
\begin{equation}
  \begin{split}
  \mathbf{z}_t=\big[&\mathbf{r}_t,\,\mathbf{h}_t,\,\mathbf{p}_t,\,\mathbf{k}_t,\,s_t,\,
  b^{\mathrm{hold}}_t,\,\mathbf{1}_{m_t},\\
  &\mathbf{v}(\mathbf{c}),\,\mathbf{v}(\mathbf{c}^{-}),\,\min(\tau_t,5)/5\big],
  \end{split}
  \label{eq:cdminput}
\end{equation}
where $\mathbf{p}_t\in\mathbb{R}^6$ holds two points on the measured pen axis in the hand frame, $\mathbf{1}_{m_t}$ is the executed class, $\mathbf{c}$ and $\mathbf{c}^{-}$ are the latest and the previous command, and $\tau_t$ is the time in seconds since $\mathbf{c}$. It predicts the logit $\hat{\ell}_t$ of $D_t$, the event that the pen drops within three seconds, the mean spin rate $\hat{\omega}_t$ over the same window and, as an auxiliary target, the change $\hat{\boldsymbol{\delta}}_{t,h}$ of the reference at the horizons $\mathcal{H}$, which also lets us compare a learned prediction of the reference with the explicit preview. The head is then trained with the loss
\begin{equation}
  \begin{split}
  \mathcal{L}_{\mathrm{risk}}={}&(1-D_t)\Big[\frac{\lambda}{|\mathcal{H}|J}\sum_{h\in\mathcal{H}}
  \big\|\hat{\boldsymbol{\delta}}_{t,h}-(\mathbf{r}_{t+h}-\mathbf{r}_t)\big\|^2\\
  &+(\hat{\omega}_t-\omega_t)^2\Big]+\mathrm{BCE}\big(\sigma(\hat{\ell}_t),D_t\big),
  \end{split}
  \label{eq:cdmloss}
\end{equation}
with $\lambda=4$, so samples with a drop train only the risk. The GUI reports $\sigma(\hat{\ell}_t)$ as the drop risk next to the spin rate.

\subsection{Training Data and the Inference Loop}
\label{sec:loop}

All parts of \ours learn without a computer-use agent or human labels. The motion field fits the 25 clips by \cref{eq:field}. For the risk head, we drive the hand in MuJoCo with random command sequences. Each session of at most 40\,s starts at a random clip and draws a new $\mathbf{c}$ every 4 to 10\,s: a hold with probability 0.2 and otherwise a uniform class, a uniform speed, one execution with probability 0.4 for the single-axis flip and the stable-grasp rotation, and new posture offsets with probability one half. We log $\mathbf{q}_t$, $\mathbf{r}_t$, $\mathbf{h}_t$, $\mathbf{p}_t$, the commands and every drop at 10\,Hz, for 500 sessions or 5.1 hours, since a session ends when the pen drops, and take a sample every 0.5\,s. These sessions were recorded with the clips, which the motion field reproduces closely (\cref{sec:exp-ablation}). The text encoder trains on the synthesized sentences of 23 intents. All models are small networks that train on the CPU of one Mac mini and without any GPU.

At run time the parts close the loop of \cref{fig:pipeline}b. The simulator advances at 50\,Hz in wall-clock time, and at each step the CDM produces $\mathbf{r}_t$ by \cref{eq:reference} and the policy produces $\mathbf{q}_t$ by \cref{eq:residual}. When the agent submits a sentence $w$, the text encoder maps $(w,\mathbf{c}^{-})$ to $\mathbf{c}$ by \cref{eq:text,eq:decode}, and the CDM applies it at the next control step. Ten times per second the CDM updates its preview and its risk on the GUI, which the agent reads before its next command. A person or a script can use the same text box and buttons, so the same loop runs unchanged with or without Skydive. In simulation, a safety filter also tests planned changes in shadow copies of the simulator, which we describe with the setup in \cref{sec:exp-setup}.

\section{Experiments}
\label{sec:exp}

We evaluate \ours with Skydive~\citep{openai2026skydive} in simulation. The results answer three questions in order. Can a computer-use agent steer pen spinning in real time, and what does the CDM add over drawing the curve directly? Does the hand keep the pen while commands change the curve? Do the text encoder and the preview give the agent what it needs, namely the right parameters for unseen sentences and an accurate view of where the curve is heading? The ablations then test three design choices: the explicit preview, the motion field and the predictive safety filter.

\subsection{Setup}
\label{sec:exp-setup}

\paragraph{Platform.}
The Wuji Hand~2 has $J=20$ actuated joints, four per finger. We simulate it holding a pen in MuJoCo~\citep{todorov2012mujoco}, with four physics steps per 20\,ms control step, and use the residual policies of wuji-mjlab\footref{fn:wuji}, one per motion class, unchanged. The action library holds the 25 reference clips of the five classes that these policies follow to the end at normal speed, 322\,s in total. Simulation, models and training all run in JavaScript on the CPU of a single Apple M4~Pro Mac mini, and the live GUI runs in a foreground browser tab on that same machine.

\paragraph{Protocols.}
We use four protocols. (i)~\emph{Agent trials}: Skydive operates the live GUI, 20 trials per interface. (ii)~\emph{Random-command sessions}: sessions of 40\,s with a new command every 4 to 10\,s, drawn as in \cref{sec:loop}. (iii)~\emph{Long runs}: 25 runs of 45\,s that spin in one class through several clip continuations. (iv)~\emph{Clip playback}: each of the 25 clips played once in full. For the text encoder, the validation split holds 906 phrasings left out of the same LLM batches as the 3,621 training phrasings, and the test split holds 1,035 phrasings that the LLM wrote with new words and sentence structures, with all duplicates of training phrasings removed. We draw 5,000 sentences of 1 to 3 intents from each split. For the CDM, every tenth of the 500 recorded sessions is held out, which leaves 50 held-out sessions for testing.

\paragraph{Metrics and baselines.}
A run \emph{holds} the pen if the pen never drops before the run ends. In clip playback, the pen drops once its center is more than 8\,cm from the reference pen position. In closed-loop sessions, it drops once its center is more than 20\,cm from the wrist or 10\,cm below its initial height. We also report the time held and the accumulated pen rotation. The text encoder is scored by exact match over all parameter fields, and the preview by the RMSE in radians of the predicted reference curve over the 20 joints. The baseline for the agent is \emph{direct drawing}, in which Skydive draws the joint-slider curve itself with strokes. The two baselines for the preview are the \emph{hold-still} prediction $\hat{\mathbf{r}}_{t+h}=\mathbf{r}_t$ and the \emph{learned head} of the CDM trained by \cref{eq:cdmloss}.

\paragraph{Safety filter.}
A change at a safe node of the switching graph can still lose the pen, because the graph is built from states along the clips, while during a run the pen drifts away from them. As in predictive safety filters~\citep{wabersich2021predictive} and shielding~\citep{alshiekh2018safe}, we roll every planned change forward in a shadow copy of the simulator before it reaches the hand. From two seconds before a planned change, \emph{lookahead} rolls out four candidate landings until four seconds after the change: the node given by the graph and the three phases of the target class closest to the current hand and pen state. It takes the candidate that keeps the pen and turns it the most. Every 0.5\,s, a \emph{watchdog} rolls the current plan three seconds ahead and, if the pen drops, adopts the first of six fallback actions that keeps the pen. In the browser, these rollouts run in four background workers, so the 50\,Hz control loop never has to wait.

\paragraph{Training.}
All three models train with Adam on the same CPU: the text encoder (455,179 parameters) for 30 epochs of 40,000 synthesized sentences in 161\,s, the motion field for 400 epochs over the 25 clips in about 28 minutes, and the risk head (117,626 parameters) for 30 epochs on 30,633 samples from the other 450 recorded sessions in 132\,s.

\subsection{Results}
\label{sec:exp-results}

\begin{figure}[t]
  \centering
  \includegraphics[width=\columnwidth]{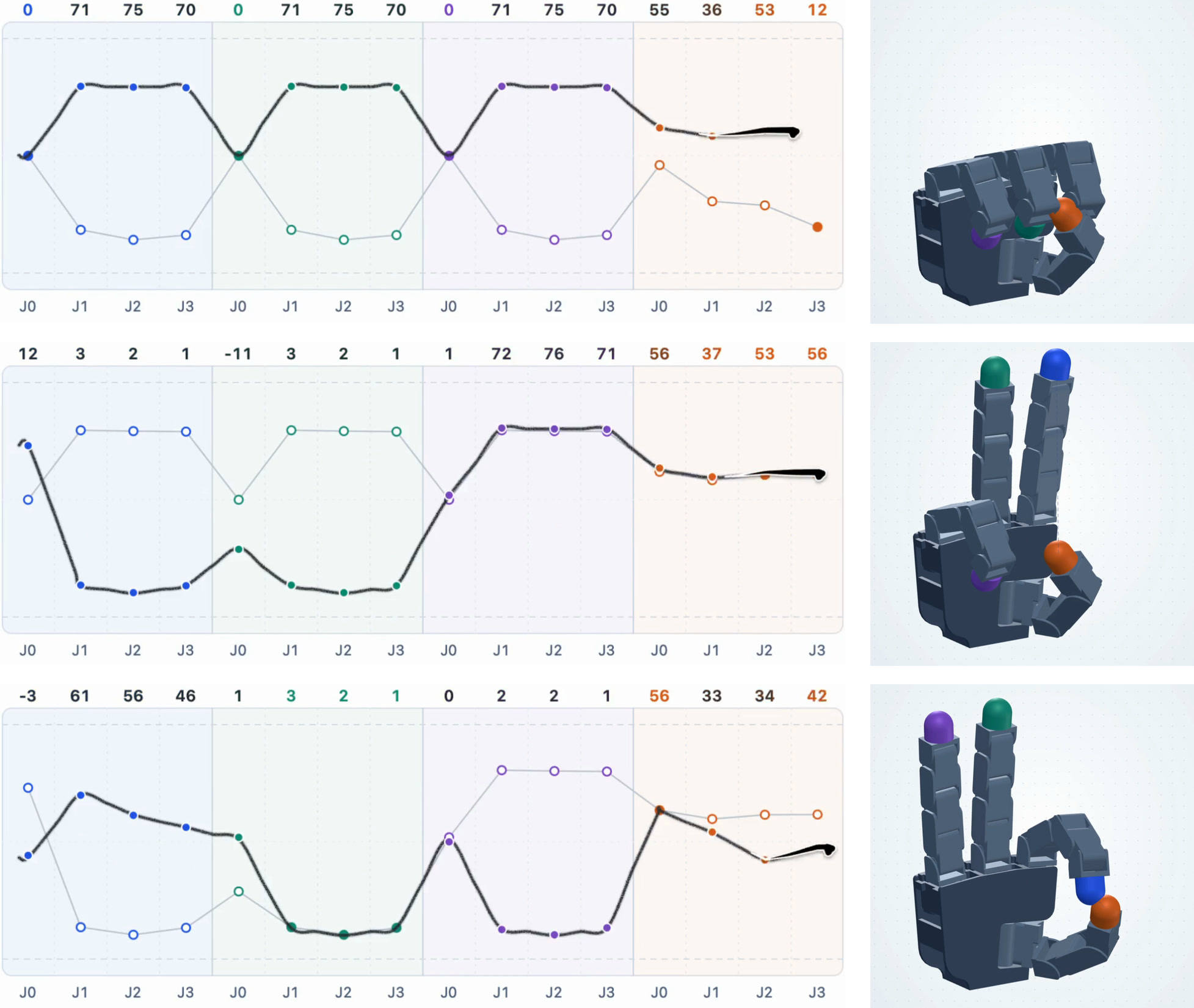}
  \caption{\textbf{Skydive sets a whole hand pose with one stroke on the joint-slider curve.} Frames from a screen recording on a 16-joint Allegro Hand in kinematic simulation. Left: the stroke (black) just before release, drawn over the previous pose (hollow dots), with the new joint angles on top. The four bands are the index, middle, ring and thumb joints. Right: the resulting pose. From top to bottom: a fist, a victory sign and an approximate OK sign.}
  \label{fig:gesture}
\end{figure}

\begin{table}[t]
  \caption{\textbf{Skydive spins the pen only through the CDM.} 20 trials per interface in the live GUI. Time: from frame capture to the end of one agent action. With direct drawing the curve changes once per stroke, while the CDM redraws it at every control step.}
  \label{tab:agent}
  \centering
  \small
  \setlength{\tabcolsep}{4pt}
  \begin{tabular}{lccc}
    \toprule
    Skydive writes & Time (s) & Curve update & Trials $\uparrow$ \\
    \midrule
    The curve, by strokes & 0.87 & 0.87\,s & 0/20 \\
    \rowcolor{rowgray} Commands to the CDM & 0.62 & 20\,ms & \textbf{20/20} \\
    \bottomrule
  \end{tabular}
\end{table}

\begin{table}[t]
  \caption{\textbf{The loop keeps 50\,Hz in a browser tab, and the command latency comes from waiting for a safe node.} Measured in the live GUI on the same M4~Pro Mac mini, in a foreground tab. Shading separates three groups: the control loop (median, with the 5th percentile of the rate and the 99th of the times in parentheses), model inference and command latency (both given as ranges).}
  \label{tab:realtime}
  \centering
  \small
  \begin{tabular}{lc}
    \toprule
    Quantity & Measured \\
    \midrule
    Control rate (Hz) & 50.0 (47.9) \\
    Time per control step (ms) & 1.8--1.9 (3.6--4.5) \\
    Lag behind wall clock (ms) & 5 (7) \\
    \midrule
    Text encoder (ms) & 0.1--5 \\
    CDM preview (ms) & 0.2 \\
    \midrule
    Command to reference change (ms) & 2.5--25 \\
    Command to hold (s) & 0.25--0.35 \\
    Command to class switch (s) & 0.3--4.6 \\
    \bottomrule
  \end{tabular}
\end{table}

\paragraph{Skydive steers pen spinning only through the CDM.}
On the joint-slider curve, one stroke sets a whole pose. Starting from the open hand of a 16-joint Allegro Hand in kinematic simulation, Skydive forms a fist, a victory sign and an approximate OK sign with one stroke each (\cref{fig:gesture}), moving 13, 16 and 12 joints that would take 41 drags on separate sliders. With a pen in the hand, the same strokes fail: drawing the curve itself, Skydive completes pen spinning in none of 20 trials, and through the CDM it spins the pen in all 20 (\cref{tab:agent}). The cause is time. One stroke takes 0.87\,s from frame capture to the release of the pointer, so it lands 43 control steps after the frame it was planned on. Through the CDM, Skydive still needs 0.62\,s to plan a command, but the curve no longer waits for it. One CDM step takes 98\,$\mu$s, about 0.5\% of the 20\,ms control step, so the CDM redraws the curve at each of the 31 control steps that pass in the meantime, and the whole loop holds 50\,Hz in a browser tab (\cref{tab:realtime}). A command reaches the reference curve within 25\,ms, although a hold takes effect only after 0.25 to 0.35\,s and a class switch after up to 4.6\,s, because the CDM waits for a safe node. In the scripted session of \cref{fig:teaser}, four commands (``Spin the pen around one axis'', ``Faster'', ``Hold it still'' and ``Switch to multi-axis spinning'') pass through the text box, and the pen turns by 1099\textdegree\ in 28\,s without a drop.

\begin{figure*}[t]
  \centering
  \includegraphics[width=\textwidth]{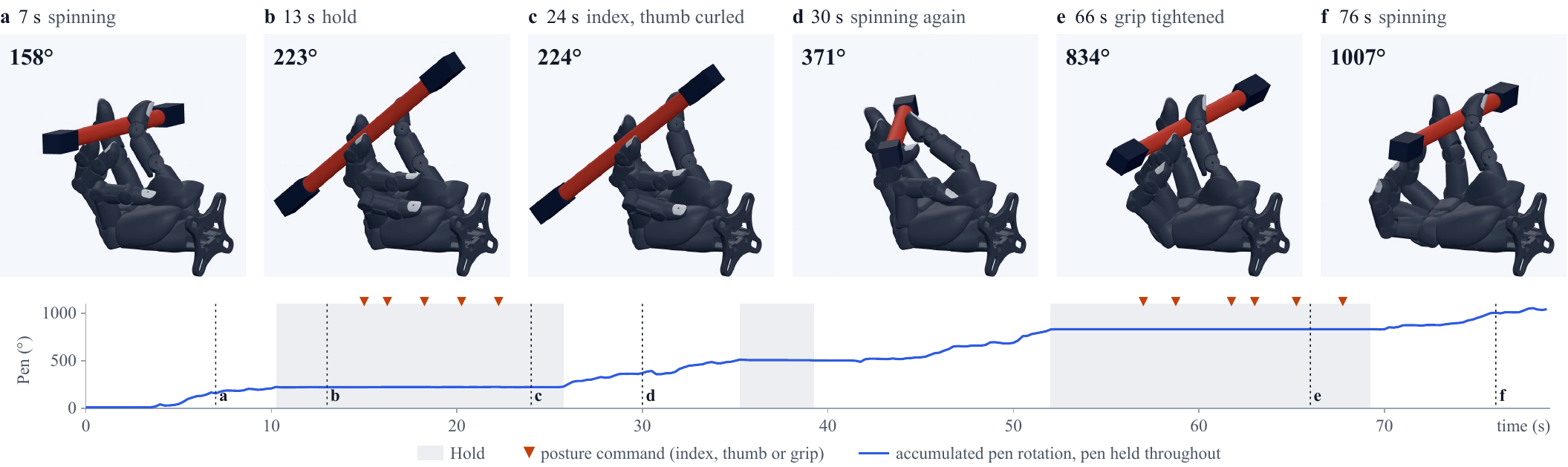}
  \caption{\textbf{A live GUI session keeps the pen through holds, posture changes and resumes.} A person issues commands with the GUI buttons for 79\,s. Frames (a) to (f) show the simulated hand at the marked times together with the accumulated pen rotation. Below, the shaded intervals are holds and the triangles mark the eleven posture commands on the index, thumb and grip offsets of the hand.}
  \label{fig:live}
\end{figure*}

\paragraph{The hand keeps the pen while commands change the curve.}
Under a new random command every 4 to 10\,s, the full system keeps the pen in 36 of 40 sessions, holds it for 39.1 of the 40\,s on average and turns it by 653\textdegree\ per session. Commands that only change speed or posture are held across the ranges that the GUI exposes: in clip playback, speed factors between 0.75 and 1.5 hold 21 to 25 of the 25 clips while the median spin rate rises from 15.8 to 37.0\textdegree/s, and grip offsets of $\pm0.05$\,rad hold 21 and 20 clips. The same loop serves a person. In the session of \cref{fig:live}, a person issues commands with the GUI buttons for 79\,s, and the pen stays in the hand through four resumes, four holds and eleven posture changes while it turns from 11\textdegree\ to 1044\textdegree. The simulated hand starts to move 2 to 17\,ms after each click and spins again with the new posture after each resume.

\begin{table}[t]
  \caption{\textbf{The text encoder recovers the class and the flags of unseen sentences, and most errors are graded changes.} Exact-match Acc. (\%) over 5,000 sentences of 1 to 3 intents per split.}
  \label{tab:text}
  \centering
  \small
  \setlength{\tabcolsep}{4.5pt}
  \begin{tabular}{lcccccc}
    \toprule
    Split & All & Class & Hold & Speed & Once & Posture \\
    \midrule
    Val & 90.1 & 98.9 & 98.9 & 96.6 & 99.3 & 94.9 \\
    \rowcolor{rowgray} Test & 73.6 & 96.4 & 96.7 & 90.8 & 97.5 & 86.0 \\
    \bottomrule
  \end{tabular}
\end{table}

\paragraph{The text encoder maps unseen sentences to the right parameters.}
All fields are right for 90.1\% of validation sentences and for 73.6\% of test sentences, whose wording and sentence structure are new (\cref{tab:text}). The class and the two flags, which decide what the hand does, stay above 96\% on both splits. The errors concentrate on speed and posture, where a phrase such as ``a touch firmer'' must become a number of steps. Encoding a sentence takes a median of 0.05\,ms in Node and between 0.1 and 5\,ms in the live GUI.

\begin{figure*}[t]
  \centering
  \includegraphics[width=\textwidth]{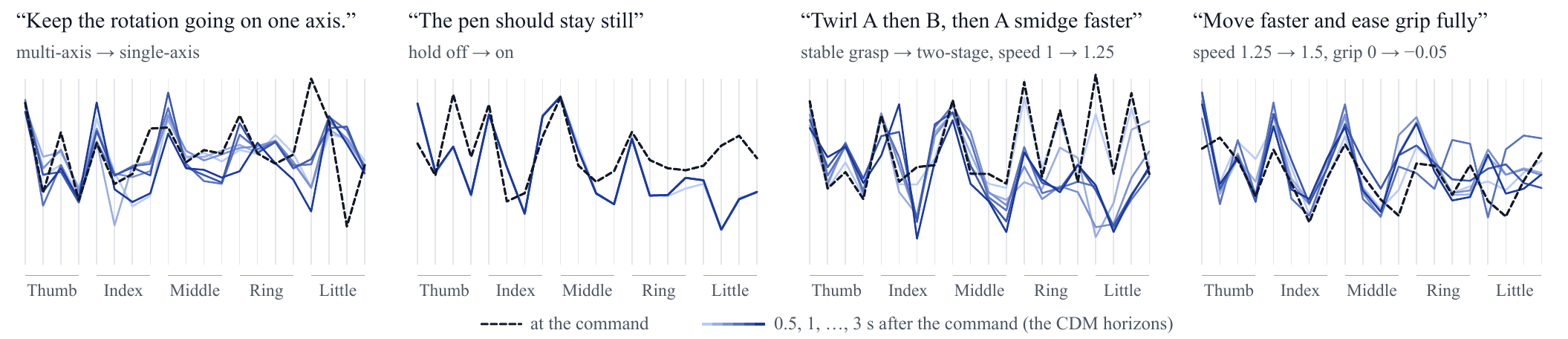}
  \caption{\textbf{A command changes where the curve is heading before the curve shows it.} Four commands from the recorded sessions, each with an English training phrasing that the text encoder decodes into the logged parameters (second line). Each panel draws the 20 sliders at the command (dashed) and 0.5 to 3\,s after it, the six horizons of the preview of \cref{eq:preview}.}
  \label{fig:data}
\end{figure*}

\begin{table}[ht]
  \caption{\textbf{The CDM preview predicts the reference curve better than a learned head at every horizon.} RMSE (rad) over the 20 sliders on 3,410 samples of the 50 held-out command sequences, replayed with the motion field drawing every reference curve.}
  \label{tab:cdm}
  \centering
  \small
  \setlength{\tabcolsep}{4pt}
  \begin{tabular}{lcccccc}
    \toprule
    Horizon (s) & 0.5 & 1 & 1.5 & 2 & 2.5 & 3 \\
    \midrule
    Hold still & 0.194 & 0.253 & 0.278 & 0.295 & 0.307 & 0.317 \\
    Learned head & 0.126 & 0.163 & 0.186 & 0.203 & 0.219 & 0.234 \\
    \rowcolor{rowgray} Preview & \textbf{0.035} & \textbf{0.086} & \textbf{0.122} & \textbf{0.153} & \textbf{0.182} & \textbf{0.210} \\
    \bottomrule
  \end{tabular}
\end{table}

\paragraph{The preview shows where the curve is heading.}
A class switch can take seconds to reach the hand, and at the moment a command arrives the current curve shows none of its effect (\cref{fig:data}): after a class switch the curve leaves the shape it had, after a hold it settles into one pose within about 0.5\,s, and after speed and grip changes it keeps moving within the same class. The preview of \cref{eq:preview} anticipates these changes at every horizon (\cref{tab:cdm}). Its RMSE is 0.035\,rad at 0.5\,s and 0.210\,rad at 3\,s, and 0.144\,rad over all horizons, against 0.277\,rad for the hold-still prediction. The rollout of three seconds takes 0.2\,ms, so the GUI refreshes the preview ten times per second at no cost to the 50\,Hz control loop.

\subsection{Ablations}
\label{sec:exp-ablation}

\paragraph{Can a learned predictor replace the explicit preview?}
It cannot (\cref{tab:cdm}). The learned head errs by 0.192\,rad over all horizons against 0.144\,rad for the preview, and by 3.6 times as much at 0.5\,s. The gap is largest in the first second after a command, 0.198 against 0.101\,rad, because the preview runs the same dynamics that later draw the curve and so knows the pending change and the next safe node, while the head has to infer both from the state of hand and pen. More learning does not close this gap. On the held-out sessions as recorded with the clips, where the head errs by 0.190\,rad, a head twice as wide overfits, and adding the curve history and four times as many training samples lowers the error only to 0.184\,rad. The head matches the preview only in windows where the watchdog rescues the pen, with 0.204 against 0.208\,rad on 579 samples, since the preview leaves out the contact that triggers a rescue. Contact is what the head is for: it predicts the mean spin rate with a mean absolute error of 12.7\textdegree/s and the drop risk with an AUC of 0.868, on held-out test samples of which only 0.7\% precede a pen drop.

\begin{table}[ht]
  \caption{\textbf{The motion field keeps the pen about as well as the clips that it replaces.} Gray row: the 25 clips, each played once in full. Other rows: 40 random-command sessions of 40\,s with the full safety filter, with the reference curve drawn either from the original clips or from the motion field.}
  \label{tab:fieldabl}
  \centering
  \small
  \begin{tabular}{lcc}
    \toprule
    Reference from & Clips & Motion field \\
    \midrule
    \rowcolor{rowgray} Clips held $\uparrow$ & 25/25 & 23/25 \\
    \midrule
    Sessions held $\uparrow$ & 35/40 & 36/40 \\
    Time held, mean (s) $\uparrow$ & 38.7 & 39.1 \\
    Rotation (\textdegree) $\uparrow$ & 595 & 653 \\
    \bottomrule
  \end{tabular}
\end{table}

\paragraph{Does the motion field cost stability compared with the clips?}
It does not inside the loop (\cref{tab:fieldabl}). Over all frames the joint RMSE of the field is 0.0074\,rad with a maximum error of 0.090\,rad, and the reference pen axis, the link positions and the spin angle are off by 1.5\,mm, 0.19\,mm and 8.0\textdegree. Played from the field, 23 of the 25 clips hold. Keeping the clip joints and only recomputing the link positions by forward kinematics also holds 23, so the two lost clips reflect how little reference error the policies tolerate. Under random commands, the field keeps the pen in 36 of the 40 sessions, against 35 of 40 with the original 25 clips.

\begin{table}[t]
  \caption{\textbf{Both parts of the safety filter are needed to keep the pen.} Long runs: 25 runs of 45\,s in one class. Random commands: 80 sessions of 40\,s. The reference comes from the clips, and a dash marks settings not run. The long runs used only the first two of the fallback actions.}
  \label{tab:filter}
  \centering
  \small
  \setlength{\tabcolsep}{3.5pt}
  \begin{tabular}{lcc}
    \toprule
    Safety filter & Long runs $\uparrow$ & Random commands $\uparrow$ \\
    \midrule
    Switching graph only & 11/25 & -- \\
    + lookahead & 16/25 & -- \\
    \rowcolor{rowgray} + lookahead + watchdog & \textbf{25/25} & \textbf{70/80} \\
    \bottomrule
  \end{tabular}
\end{table}

\paragraph{Are lookahead and watchdog both needed?}
Both are (\cref{tab:filter}). With the switching graph alone, 11 of 25 long runs hold. Choosing the landing by lookahead raises this to 16 and the watchdog to all 25, because only a rollout from the current simulator state accounts for the drift of the pen from the clips. Random command sequences are harder, because each command may land the pen in a state that no clip visits, and the full filter keeps the pen in 70 of 80 sessions. The filter does not keep the pen by stopping it: with six fallback actions instead of two, the drops fall from 18 to 10 of 80 sessions while the spin rate hardly changes.

\section{Conclusion}
\label{sec:conclusion}

\ours lets a computer-use agent steer a dexterous hand through the same kind of GUI that a person would use. On its GUI, Skydive sets a hand pose with one stroke, and through its CDM it spins a pen in all 20 trials, a motion that strokes of 0.87\,s cannot follow. Its GUI replaces the separate joint sliders with one curve over all joints, and its semantic Curve Dynamics Model turns commands into the evolution of that curve at the rate of contact, while a frozen residual policy adds the correction from the pen state. The agent writes intent every few seconds, and the model writes the curve every 20\,ms and shows the agent where it is heading. On pen spinning in simulation, this division of labor keeps the pen in 36 of 40 sessions under random commands and runs at 50\,Hz in a browser, with models that train on one CPU without any computer-use agent. The next steps are to measure how much the preview helps a live computer-use agent, to move the loop to a real hand, where a digital twin or the risk head must replace the shadow copies, and to build motion fields for many other in-hand manipulation tasks.

\bibliography{example_paper}
\bibliographystyle{icml2027}

\end{document}